\documentclass[11pt,letterpaper]{article}
\usepackage[margin=1in]{geometry}
\usepackage{amsmath,amssymb,amsthm}
\usepackage{graphicx}
\usepackage{cite}
\usepackage[hidelinks]{hyperref}

\newcommand{\E}[2]{\mathbb{E} _{ #1 }  \left[ #2 \right]}
\newcommand{\Prob}[2]{\mathbb{P} _{ #1 } \left\{ #2 \right\}}
\newcommand{\R}{\mathbb{R}}
\newcommand{\norm}[1]{\left\lVert #1 \right\rVert}
\newcommand{\abs}[1]{\left| #1 \right|}
\newcommand{\eps}{\varepsilon}
\newcommand{\gfun}{g}
\newcommand{\D}{\mathrm{d}}
\newcommand{\Ccal}{ \mathcal{C}_{\alpha} }
\newcommand{\FAR}[1]{\mathrm{FAR} \left( #1 \right)}
\newcommand{\WADDth}[1]{\mathrm{WADD} _{ \theta } \left( #1 \right)}
\newcommand{\SADDth}[1]{\mathrm{SADD} _{ \theta } \left( #1 \right)}
\DeclareMathOperator*{\esssup}{ess\,sup}

\newtheorem{theorem}{Theorem}
\newtheorem{lemma}{Lemma}

\newtheorem{corollary}{Corollary}

\theoremstyle{definition}
\newtheorem{remark}{Remark}

\title{A Predictive Framework for\\Non-Stationary Change-Point Detection}
\author{Alex Huang, Jonghyeok Lee, and Yao Xie\\[4pt]
  \small H. Milton Stewart School of Industrial and Systems Engineering\\
  \small Georgia Institute of Technology, Atlanta, GA, USA}
\date{}

\begin{document}
\maketitle

\begin{abstract}
We study sequential change detection when the post-change distribution is unknown and evolves with time since the change. We propose a predictive framework that combines CUSUM with window-limited estimation. For each candidate change point, the detector maintains a separate predictor based on either plug-in estimation or Bayesian posterior prediction. We use the supermartingale property of the predictive likelihood ratios under the no-change law to bound the average run length to false alarm from below. We then bound the worst-case detection delay in terms of cumulative prediction regret. When the time required to accumulate a given amount of information is asymptotically the same across change points, we derive a matching minimax lower bound. Under suitable regularity conditions, each procedure is first-order asymptotically optimal if the positive part of its cumulative prediction regret is negligible relative to the cumulative post-change Kullback--Leibler information. Numerical experiments illustrate how prediction error affects detection delay at targeted false-alarm rates.
\end{abstract}

\section{Introduction}

Sequential change detection aims to detect a distributional change as quickly as possible while controlling false alarms~\cite{lorden1971procedures,pollak1985optimal}. Much of the literature assumes that observations are independent and identically distributed (i.i.d.) within each of the pre- and post-change regimes~\cite{tartakovsky2014sequential}. In practice, historical data may adequately characterize normal behavior, whereas the post-change distribution is often unknown and evolves over time. The detector must therefore learn the evolving distribution while detecting the change.

For unknown but stationary post-change distributions, \cite{xie2023window} combined CUSUM with sliding-window parameter estimation, and \cite{halme2026adaptive} adaptively combined predictions from windows of different lengths. Non-stationarity introduces an additional difficulty: different candidate change-points may imply different predictive distributions even when the underlying parameter is known. In this setting, \cite{liang2023nonstationary} established that cumulative Kullback--Leibler (KL) information governs first-order detection delay and developed a window-limited generalized likelihood ratio (WL-GLR) procedure for unknown parameters. However, maximizing the likelihood over the parameter generally destroys the likelihood-ratio martingale structure under the no-change measure, complicating false alarm control.

A natural alternative is to predict each observation using only past data~\cite{LordenPollak2005,cao2018sequential}. This non-anticipating construction simplifies false alarm control at the cost of prediction error. \emph{How much prediction error can a detector tolerate without sacrificing first-order detection optimality?}

We address this question through a unified predictive framework for non-stationary sequential change detection. Our window-limited CUSUM maintains a separate predictor for each candidate change-point using either plug-in estimation or Bayesian posterior prediction. Both procedures admit a common non-asymptotic false alarm guarantee. We derive a detection delay upper bound in terms of cumulative prediction regret and a matching minimax lower bound under suitable regularity conditions. Consequently, either procedure is first-order asymptotically optimal whenever its positive cumulative regret is negligible relative to cumulative KL information, uniformly over post-change blocks.
Numerical experiments illustrate the resulting differences in detection performance.

\section{Set-up}
\label{sec:setting}

Given a sequence of independent observations $\{X_n\}_{n\geq 1}$, we aim to detect an unknown deterministic change-point $\nu \geq 1$. Before the change, $X_1,\ldots,X_{\nu-1}$ are i.i.d. with density $p_0$. After the change, $X_\nu,X_{\nu+1},\ldots$ have densities $p_{1,\nu,\nu}^{\theta},p_{1,\nu+1,\nu}^{\theta},\ldots$, respectively, where the evolution of the post-change distribution is parametrized by an \emph{unknown} parameter $\theta\in\Theta$. Here, $p_{1,n,k}^{\theta}$ denotes the density of $X_n$ when the change occurs at time $k\leq n$. In general, the post-change distribution may depend on the change-point. A special case is the \emph{age-dependent} model, where $p_{1,n,k}^{\theta}\equiv p_{1,n-k}^{\theta}$ for $n\geq k$, so that the post-change distribution depends only on the time elapsed since the change.

Let $\mathbb{P}_{\nu,\theta}$ and $\mathbb{E}_{\nu,\theta}$ denote the probability measure and expectation under a change at $\nu$ with parameter $\theta$, and $\mathbb{P}_\infty$ and $\mathbb{E}_\infty$ their no-change counterparts. Let $\mathcal F_n=\sigma(X_1, \ldots, X_n)$, with $\mathcal F_0$ trivial. A detection rule is a stopping time $\tau$ with respect to the filtration $({\cal F}_n)_{n \ge 0}$, with values in $\{1, 2, \dots\} \cup \{\infty\}$.

\section{Detection Procedures}

We consider several likelihood-ratio-based procedures for change-point detection.
For $n \geq k \geq 1$ and $\theta \in \Theta$, define the log-likelihood ratio of $X_n$ for a hypothesized change-point $k$ and post-change parameter $\theta$ as
\begin{equation}
\label{eq:llr}
    Z_{n,k}^{\theta} := \log \frac{p_{1,n,k}^{\theta}(X_n)}{p_0(X_n)}.
\end{equation}
The corresponding cumulative log-likelihood ratio and likelihood ratio over $X_k,\ldots,X_n$ are
\begin{equation}
\label{eq:lambda}
    \lambda_{n,k}^{\theta} := \sum_{i=k}^{n} Z_{i,k}^{\theta},
    \qquad
    \Lambda_{n,k}^{\theta} := \exp\left(\lambda_{n,k}^{\theta}\right),
\end{equation}
respectively.

\subsection{Existing Procedures}
\label{sec:existing}

\paragraph{Exact CUSUM}
When the post-change parameter $\theta$ is known, the exact CUSUM serves as an oracle procedure. Its detection statistic is
\[
W_n:=\max\Big\{0,\max_{1\leq k\leq n}\lambda_{n,k}^{\theta}\Big\},
\]
and the corresponding stopping time is
\[
\tau_{\rm CUSUM}(b):=\inf\{n\geq 1: W_n\geq b\},
\]
where $b>0$ is calibrated to satisfy a prescribed false alarm constraint.

For non-stationary post-change distributions, the CUSUM statistic has a different recursive structure from the i.i.d. case. For each hypothesized change-point $k$, the corresponding \emph{branch} statistic admits the recursion
\begin{equation}
\label{eq:CUSUM_recursion}
\lambda_{n,k}^{\theta}
=\lambda_{n-1,k}^{\theta}+Z_{n,k}^{\theta},
\quad \lambda_{k-1,k}^{\theta}=0.
\end{equation}
Consequently,
\begin{equation}
\label{eq:CUSUM}
W_n=\max\Big\{0,\max_{1\leq k\leq n}
\big[\lambda_{n-1,k}^{\theta}+Z_{n,k}^{\theta}\big]\Big\}.
\end{equation}
In the stationary case, $p_{1,n,k}^{\theta}\equiv p_1^\theta$, the increment $Z_{n,k}^{\theta}$ does not depend on $k$, and \eqref{eq:CUSUM} reduces to the classical CUSUM recursion
\[
W_n=\max\Big\{0,W_{n-1}
+\log\frac{p_1^\theta(X_n)}{p_0(X_n)}\Big\}.
\]
This observation motivates the window-limited procedures below.

\paragraph{Window-limited generalized likelihood ratio (WL-GLR)}
When $\theta$ is unknown, the WL-GLR procedure~\cite{liang2023nonstationary} maximizes the likelihood ratio over the post-change parameter for each of the most recent $m_b$ candidate change-points:
\begin{equation}
\label{eq:glr}
\tau_{\rm G}(b):=\inf\left\{n\geq 1:
\max_{\max(1,n-m_b+1)\leq k\leq n}
\sup_{\theta\in\Theta_b}\lambda_{n,k}^{\theta}
\geq b\right\},
\end{equation}
where $\Theta_b\nearrow\Theta$ are compact sets. For each candidate change-point $k$, this corresponds to replacing $\theta$ by its maximum likelihood estimate (MLE) based on $X_k,\ldots,X_n$, including the current observation $X_n$.

\subsection{Window-Limited CUSUM Procedures}
\label{sec:rule}

In general, the exact CUSUM procedure in \eqref{eq:CUSUM} requires infinite memory, since the number of branches grows with time. To limit computation and memory, we retain only the most recent $m$ branches, each corresponding to a candidate change-point. One has the option to downsample candidate change-point locations to further reduce computation; here, we focus on consecutive candidate change-points. When the post-change parameter is unknown, we consider two predictive schemes based on adaptive plug-in estimation and Bayesian posterior prediction.

\paragraph{Adaptive plug-in estimator} Following Lorden and Pollak~\cite{LordenPollak2005},
we estimate the parameter separately for each candidate
change point $k$ using only observations prior to $X_n$.
For $n>k$, choose a measurable MLE. This amounts to, in \eqref{eq:CUSUM_recursion}, replacing $\theta$ in each branch by an estimate computed from past observations of that branch. For a hypothesized change-point $k$ and $n>k$, let
\begin{equation}
\label{eq:plugin-est}
\widehat\theta_{n,k}\in
\arg\max_{\theta\in\Theta_b}
\sum_{i=\max(k,n-w)}^{n-1}
\log p_{1,i,k}^{\theta}(X_i),
\end{equation}
with a measurable choice of the maximizer, and let $\widehat\theta_{k,k}\in\Theta$ be a fixed initial value. Here $w\geq 1$ is the \emph{estimation window length}. We also allow $w=\infty$, in which case all observations $X_k,\ldots,X_{n-1}$ are used. Thus, $\widehat\theta_{n,k}$ is determined before observing $X_n$. More generally, any estimator based only on $X_k,\ldots,X_{n-1}$ can be used in place of the MLE, including recursively updated online estimators~\cite{LordenPollak2005,cao2018sequential}.

The detection statistic of branch $k$ is obtained by replacing $\theta$ in \eqref{eq:CUSUM_recursion} by the current estimate $\widehat\theta_{n,k}$:
\begin{equation}
\label{eq:plugin-rec}
\widehat\lambda_{n,k}
=\widehat\lambda_{n-1,k}
+Z_{n,k}^{\widehat\theta_{n,k}},
\quad \widehat\lambda_{k-1,k}=0.
\end{equation}
Equivalently, $\widehat\lambda_{n,k}=\sum_{i=k}^{n}
Z_{i,k}^{\widehat\theta_{i,k}}$. Previously accumulated terms remain unchanged as the estimate is updated.

Since both the post-change density and the parameter estimate depend on $k$, we maintain a separate recursion for each candidate change-point. The window-limited CUSUM procedure is
\begin{equation}
\label{eq:WL-ACUSUM}
\tau_{\rm WL-CUSUM}(b):=
\inf\Big\{n\geq 1:
\max_{\max(1,n-m+1)\leq k\leq n}
\widehat\lambda_{n,k}\geq b\Big\},
\end{equation}
where
$m \ge 1$ is the number of retained branches, which controls how far back a candidate change-point is considered.

\paragraph{Mixture procedure}
Let $\Pi$ be a probability measure on $\Theta$, the \emph{prior}, fixed independently of the threshold $b$. For $1\leq k\leq n$, define the mixture likelihood ratio
\begin{equation}
\label{eq:mixture}
L_{n,k}:=\int_\Theta\Lambda_{n,k}^{\theta}\,\Pi(\D\theta)
=\int_\Theta e^{\lambda_{n,k}^{\theta}}\,\Pi(\D\theta),
\end{equation}
with $L_{k-1,k}=1$. This statistic also appears in the false alarm analysis of the WL-GLR procedure in~\cite[Lemma~3]{liang2023nonstationary}.

Let $\Pi_{k-1,k}=\Pi$, and for $n\geq k$, let $\Pi_{n,k}$ denote the posterior distribution of $\theta$ given $X_k,\ldots,X_n$. The posterior and the mixture likelihood ratio admit the recursions
\begin{align*}
\Pi_{n,k}(\D\theta)
&\propto p_{1,n,k}^{\theta}(X_n)\,\Pi_{n-1,k}(\D\theta),\\
L_{n,k}
&=L_{n-1,k}
\frac{\int_\Theta p_{1,n,k}^{\theta}(X_n)
\,\Pi_{n-1,k}(\D\theta)}{p_0(X_n)}.
\end{align*}
Thus, the mixture procedure replaces the plug-in predictive density by the posterior predictive density computed from $X_k,\ldots,X_{n-1}$. Each branch stores only $L_{n,k}$ and its posterior, which admits a closed-form update for conjugate priors.

For a threshold $b>0$, the \emph{window-limited mixture procedure} is
\begin{equation}
\label{eq:rule}
\tau_{\rm M}(b):=\inf\left\{n\geq 1:
\max_{\max(1,n-m+1)\leq k\leq n}
\log L_{n,k}\geq b\right\}.
\end{equation}
For both procedures, we allow $m=\infty$, in which case the maximum is over $1\leq k\leq n$. In the asymptotic analysis, we allow $m=m_b$ to depend on the threshold $b$.

\paragraph{A unified predictive formulation}
Both procedures admit a common \emph{predictive likelihood ratio} representation:
\begin{equation}
\label{eq:predictive}
\widetilde L_{n,k}:=\prod_{i=k}^{n}
\frac{\int_\Theta p_{1,i,k}^{\theta}(X_i)
\,\Pi_{i-1,k}(\D\theta)}{p_0(X_i)},
\end{equation}
with $\widetilde L_{k-1,k}=1$. Here, more generally, $\Pi_{i-1,k}$ denotes a probability measure on $\Theta$ determined by $X_k,\ldots,X_{i-1}$. Each factor in \eqref{eq:predictive} is the likelihood ratio of $X_i$ under a one-step predictive density constructed from past observations only.

For the mixture procedure, $\Pi_{i-1,k}$ is the Bayesian posterior, and the product in \eqref{eq:predictive} telescopes to yield $\widetilde L_{n,k}=L_{n,k}$. For the plug-in procedure, $\Pi_{i-1,k}=\delta_{\widehat\theta_{i,k}}$ is a point mass, yielding $\log\widetilde L_{n,k}=\widehat\lambda_{n,k}$. This common representation enables a unified analysis of false alarms and detection delay.

\begin{remark}
The mixture procedure replaces the maximization over $\theta$ in the GLR statistic by integration with respect to $\Pi$, without requiring the compact sets $\Theta_b$. Since $\Pi$ is a probability measure,
\[
\log L_{n,k}\leq
\sup_{\theta\in\Theta}\lambda_{n,k}^{\theta}.
\]
Thus, the mixture statistic never exceeds the generalized likelihood-ratio statistic over $\Theta$. Unlike WL-GLR, both predictive procedures leave previously accumulated scores unchanged as new observations arrive.
\end{remark}

\section{Theoretical Performance}

We characterize typical performance metrics for a detection procedure: the false alarm rate, defined as
\begin{equation}
\label{eq:FAR}
    \FAR{\tau} := \frac{1}{\E{\infty}{\tau}},
\end{equation}
with $1/\infty = 0$, and for $\alpha \in (0,1)$ the constraint set is
\begin{equation}
\label{eq:class}
    \Ccal := \left\{ \tau : \FAR{\tau} \le \alpha \right\},
\end{equation}
as well as two worst-case expected detection delay metrics
by Lorden \cite{lorden1971procedures} and Pollak \cite{pollak1985optimal}, respectively
\begin{equation}
\label{eq:WADD}
    \WADDth{\tau} := \sup_{\nu \ge 1} \esssup \E{\nu,\theta}{(\tau - \nu + 1)^+ \,|\, {\cal F}_{\nu-1}}
\end{equation}
\begin{equation}
\label{eq:SADD}
    \SADDth{\tau} := \sup_{\nu \ge 1} \E{\nu,\theta}{\tau - \nu + 1 \,|\, \tau \ge \nu},
\end{equation}
where the supremum in \eqref{eq:SADD} is over the change-points with $\Prob{\infty}{\tau \ge \nu} > 0$. For every detection procedure, $\SADDth{\tau} \le \WADDth{\tau}$.

\subsection{Likelihood growth function}\label{sec:growth}

For each $\nu \ge 1$, let $\gfun_{\nu,\theta}: [0,\infty) \to [0,\infty)$ be a continuous and nondecreasing function with $\gfun_{\nu,\theta}(0) = 0$, the \emph{growth function}. As in \cite{liang2023nonstationary}, we assume that it matches the cumulative Kullback-Leibler divergence after the change-point at all positive integers:
\begin{equation}
\label{eq:growth}
    \gfun_{\nu,\theta}(N) = \sum_{i=\nu}^{\nu+N-1} \E{\nu,\theta}{Z_{i,\nu}^{\theta}}, \quad \forall N \ge 1,
\end{equation}
where $\E{\nu,\theta}{Z_{i,\nu}^{\theta}} \ge 0$ for all $i \ge \nu$, and that $\gfun_{\nu,\theta}(N) \to \infty$ as $N \to \infty$. Its inverse is
\begin{equation}
\label{eq:inverse}
    \gfun_{\nu,\theta}^{-1}(x) := \inf\left\{ s \ge 0 : \gfun_{\nu,\theta}(s) \ge x \right\}, \quad x > 0,
\end{equation}
and we assume that for each $x > 0$
\begin{equation}
\label{eq:envelope}
    \gfun_\theta^{-1}(x) := \sup_{\nu \ge 1} \gfun_{\nu,\theta}^{-1}(x)
\end{equation}
is finite. The function $\gfun_\theta^{-1}$ is the scale of the detection delay in all the results below.

\subsection{False Alarm Rate}
\label{sec:fa}

The following lemma controls the false alarm rate of $\tau_M(b)$. It requires no assumption beyond the setting of Section~\ref{sec:setting}.

\begin{lemma}
\label{lem:fa}
For every prior $\Pi$, every choice of $m$ and every threshold $b > 0$,
   $\E{\infty}{\tau_M(b)} \ge e^b,$
and therefore $\FAR{\tau_M(b)} \le e^{-b}$. In particular, if $b_\alpha = \abs{\log\alpha}$, then
\begin{equation}
\label{eq:fa}
    \FAR{\tau_M(b_\alpha)} \le \alpha \quad \text{for all}~ \alpha \in (0,1),
\end{equation}
i.e., $\tau_M(b_\alpha) \in \Ccal$.
\end{lemma}

\begin{remark}
Our proof adapts the stopping-time argument in
\cite[Lemma~2]{liang2023nonstationary} to the mixture
likelihood ratios used in the proof of
\cite[Lemma~3]{liang2023nonstationary}.
Since the mixture likelihood ratio used in our detection
statistic is itself a nonnegative supermartingale under
$\mathbb{P}_\infty$ for each fixed candidate change-point,
no comparison with the maximized likelihood is needed.
Consequently, the false alarm bound holds for every $b>0$
without any assumption on the curvature of the
log-likelihood ratio.
\end{remark}

\subsection{The Regret Condition}
\label{sec:regret}

To characterize the detection delay, the mixture statistic has to be compared with the log-likelihood ratio at the true parameter $\theta$. For $t \ge 1$ and $N \ge 1$, consider the block of $N$ observations $X_t, \dots, X_{t+N-1}$. For this block, the statistics $\lambda_{t+N-1,t}^{\theta}$ and $L_{t+N-1,t}$ are $\lambda_{n,k}^{\theta}$ and $L_{n,k}$ evaluated at $n = t+N-1$ and $k = t$.
Define the \emph{regret} of the mixture on this block by
\begin{equation}
\label{eq:regret}
    D_{t,N}^{\theta} := \lambda_{t+N-1,t}^{\theta} - \log L_{t+N-1,t} ,
\end{equation}
with $D_{t,N}^{\theta} := 0$ when both terms are $-\infty$. It is the amount by which the mixture statistic of the block falls short of the log-likelihood ratio at the true parameter.

Assume the following \emph{regret condition}: for every $\delta \in (0,1)$,
\begin{equation}
\label{eq:R}
\tag{R}
    \sup_{t \ge \nu \ge 1} \Prob{\nu,\theta}{D_{t,N}^{\theta} \ge \delta \, \gfun_{\nu,\theta}(N)} \xrightarrow{N \to \infty} 0 .
\end{equation}
That is, the regret on a block of length $N$ is negligible compared with $\gfun_{\nu,\theta}(N)$, uniformly in the change-point and in the position of the block after the change.

One way to verify \eqref{eq:R} is to control the
Hessian of the log-likelihood ratio near the true
parameter and ensure that the prior assigns
sufficient mass to its neighborhoods.

Specifically, let $B(\theta, r_0) := \{\theta' : \norm{\theta' - \theta} < r_0\}$ be a ball contained in $\Theta$, and suppose that for all $n \ge k \ge 1$ and all $x$ with $p_0(x) > 0$ the function $\theta' \mapsto \log p_{1,n,k}^{\theta'}(x)$ is finite and twice continuously differentiable on $B(\theta, r_0)$.
For the condition on the Hessian, define the \emph{curvature} of the block of $N$ observations started at $t$ by
\begin{equation}
\label{eq:curvature}
    K_{t,N} := \sup_{\theta' \in B(\theta, r_0)} \max\left\{ 0,\ \lambda_{\max}\left( -\nabla_{\theta'}^2 \lambda_{t+N-1,t}^{\theta'} \right) \right\},
\end{equation}
where $\lambda_{\max}(A)$ is the largest eigenvalue of a symmetric matrix $A$. The condition is that for every $\delta > 0$,
\begin{equation}
\label{eq:H}
\tag{H}
    \sup_{t \ge \nu \ge 1} \Prob{\nu,\theta}{K_{t,N} \ge e^{\delta \gfun_{\nu,\theta}(N)}} \xrightarrow{N \to \infty} 0 .
\end{equation}
That is, the curvature of a block of length $N$ grows subexponentially in $\gfun_{\nu,\theta}(N)$.

\begin{lemma}
\label{lem:regret}
Suppose that the prior density is bounded below
by some $\pi_0>0$ on a ball
$B(\theta,r_0)\subset\Theta$.
Then, for all $t,N\ge1$,
\begin{equation}
\label{eq:regret-bound}
    D_{t,N}^{\theta}
    \le \frac{d}{2}\log\max\{K_{t,N},r_0^{-2}\}
    + \log\frac{1}{\pi_0 v_d}+\frac12,
\end{equation}
where $v_d$ is the volume of the unit ball in
$\R^d$. Consequently, \eqref{eq:H} implies
\eqref{eq:R}.
\end{lemma}

The proof relies on a second-order Taylor expansion around $\theta$ followed by integration over a ball, as in the proof of Lemma 3 of \cite{liang2023nonstationary}.

\begin{remark}
Condition \eqref{eq:H} is the counterpart of Assumption 1 of \cite{liang2023nonstationary}: both bound the Hessian of the log-likelihood ratio of a block. Assumption 1 bounds it near the maximum-likelihood estimate under $\mathbb{P}_\infty$, by a power of $b$, and is used for the false alarm rate. Condition \eqref{eq:H} bounds it near the true parameter under $\mathbb{P}_{\nu,\theta}$, allows any growth that is subexponential in $\gfun_{\nu,\theta}(N)$, and is used for the delay.
\end{remark}

\begin{remark}
For the plug-in rule \eqref{eq:WL-ACUSUM}, the regret condition becomes \eqref{eq:R} with $\lambda_{t+N-1,t}^{\theta} - \widehat\lambda_{t+N-1,t}$ in place of $D_{t,N}^{\theta}$. For convex negative log-likelihoods, bounding this regret reduces to a problem of online convex optimization, which has been studied extensively \cite{mcmahan2017survey}; in particular, the maximum-likelihood plug-in computed from all earlier observations of the branch is follow the leader \cite[Theorem~1]{mcmahan2017survey}.
We defer further discussion to examples (c) and (d) of Section~\ref{sec:experiments}.
\end{remark}

\subsection{Detection Delay}
\label{sec:delay}

Besides the regret condition \eqref{eq:R}, the upper bound on the detection delay requires three conditions, all at the true parameter $\theta$: (i) the left-tail condition (13) of \cite{liang2023nonstationary} for the log-likelihood ratio process: for every $\delta \in (0,1)$,
\begin{equation}
\label{eq:L}
\tag{L}
    \sup_{t \ge \nu \ge 1} \Prob{\nu,\theta}{\lambda_{t+N-1,t}^{\theta} \le (1-\delta) \gfun_{\nu,\theta}(N)} \xrightarrow{N \to \infty} 0;
\end{equation}
(ii) condition (30) of \cite{liang2023nonstationary} on the number of branches: $m_b>0$ or $m_b = \infty$, and
\begin{equation}
\label{eq:W}
\tag{W}
    \liminf_{b \to \infty} \frac{m_b}{\gfun_\theta^{-1}(b)} > 1;
\end{equation}
(iii) regularity condition on the inverse growth function:
\begin{equation}
\label{eq:Gp}
\tag{G$'$}
    \lim_{u \downarrow 0} \, \limsup_{x \to \infty} \frac{\gfun_\theta^{-1}((1+u)x)}{\gfun_\theta^{-1}(x)} = 1,
\end{equation}
which holds, for instance, when $\gfun_\theta^{-1}(x)$ is asymptotically a power of $x$ or a logarithm, as in the examples of \cite{liang2023nonstationary}.

The following theorem bounds the detection delay of the window-limited mixture rule in terms of its regret, for large threshold values. For $\delta \in (0,1)$ and $b > 0$, let
\[
    N_{b,\delta} := \left\lceil \gfun_\theta^{-1}\left( \frac{b}{1-\delta} \right) \right\rceil .
\]

\begin{theorem}
\label{thm:delay}
Fix $\delta \in (0,1)$. Suppose that the convergences in \eqref{eq:L} and \eqref{eq:R} hold with $\delta/2$ in place of $\delta$, and that the number of branches $m = m_b$ of the rule $\tau_M(b)$ satisfies $N_{b,\delta} \le m_b$ for all sufficiently large $b$. Then, as $b \to \infty$,
\begin{equation}
\label{eq:delay-delta}
\begin{split}
    \SADDth{\tau_M(b)} &\le \WADDth{\tau_M(b)} \\
    &\le \gfun_\theta^{-1}\left( \frac{b}{1-\delta} \right) (1+o(1)) .
\end{split}
\end{equation}
\end{theorem}

Under the hypotheses of the following corollary, Theorem~\ref{thm:delay} applies for every sufficiently small fixed $\delta > 0$. The result is the counterpart of the upper bound (37) in Theorem 2 of \cite{liang2023nonstationary}.

\begin{corollary}
\label{cor:delay}
Suppose that conditions \eqref{eq:L}, \eqref{eq:R} and \eqref{eq:Gp} hold, and that the number of branches $m = m_b$ of the rule $\tau_M(b)$ satisfies \eqref{eq:W}. Then, as $b \to \infty$,
\begin{equation}
\label{eq:delay}
    \SADDth{\tau_M(b)} \le \WADDth{\tau_M(b)} \le \gfun_\theta^{-1}(b) (1+o(1)) .
\end{equation}
Consequently, if $b_\alpha = \abs{\log\alpha}$, then $\tau_M(b_\alpha) \in \Ccal$ for all $\alpha \in (0,1)$ and, as $\alpha \to 0$,
\begin{equation}
\label{eq:delay-alpha}
    \WADDth{\tau_M(b_\alpha)} \le \gfun_\theta^{-1}(\abs{\log\alpha}) (1+o(1)).
\end{equation}
\end{corollary}

\subsection{EDD Lower Bound}
\label{sec:optimality}
Here, we make an additional assumption
\begin{equation}
\label{eq:U}\tag{U}
\inf_{\nu\ge1}g_{\nu,\theta}^{-1}(x)\sim g_\theta^{-1}(x)
 \qquad (x\to\infty),
\end{equation}
and in age-dependent models the two side coincide.

\begin{theorem}
\label{thm:lower}
Suppose \eqref{eq:U}, \eqref{eq:Gp} and the restriction of \eqref{eq:L} to $t=\nu$ hold. Then, as $\alpha\downarrow0$,
\begin{equation}
\label{eq:lower}
\begin{aligned}
\inf_{\tau\in\Ccal}\WADDth{\tau}
 &\ge \inf_{\tau\in\Ccal}\SADDth{\tau}\\
 &\ge (1-o(1))g_\theta^{-1}(|\log\alpha|).
\end{aligned}
\end{equation}
\end{theorem}

Our proof adapts the change-of-measure argument of
Liang et al.~\cite{liang2023nonstationary}.
By changing measure at a deterministic block endpoint,
we derive the required right-tail bound from the
left-tail condition (L), avoiding a separate maximal
right-tail assumption. Condition (U) ensures that
the resulting lower bound matches the worst-case
inverse growth scale even when the growth function
depends on the change-point.

\subsection{First-order asymptotic optimality}
The false alarm and delay bounds extend to the
plug-in procedure. Indeed, by \eqref{eq:predictive},
$\sum_{k=1}^n \widetilde L_{n,k}-n$ is a
supermartingale under $\mathbb P_\infty$, so the
proof of Lemma~\ref{lem:fa} applies.
The independent-block argument in the proof of
Theorem~\ref{thm:delay} also applies with the
corresponding plug-in regret.
Consequently, under \eqref{eq:L}, \eqref{eq:R},
\eqref{eq:W}, \eqref{eq:Gp} and \eqref{eq:U},
combining \eqref{eq:delay-alpha} and
\eqref{eq:lower} gives
\[
    \SADDth{T_\alpha}
    \sim \WADDth{T_\alpha}
    \sim g_\theta^{-1}(|\log\alpha|),
\]
for either predictive procedure $T_\alpha$ with
threshold $b_\alpha=|\log\alpha|$. Thus, both
procedures are first-order asymptotically optimal.

\begin{remark}
The proof uses the regret condition \eqref{eq:R} only in \eqref{eq:block-failure}. When $\Pi$ is the point mass at $\theta$, the rule $\tau_M(b)$ is the WL-CuSum procedure of \cite{liang2023nonstationary} tuned to $\theta$, the regret is zero, and the proof reduces to that of Theorem 2 of \cite{liang2023nonstationary}. Theorem~\ref{thm:delay} uses neither \eqref{eq:W} nor \eqref{eq:Gp}:
it only requires that each block fit within the retained branches, that is, $N_{b,\delta} \le m_b$ for all sufficiently large $b$.
\end{remark}

\section{Experiments}
\label{sec:experiments}

We compare four procedures by simulation: the exact CUSUM of Section~\ref{sec:existing}, which serves as the oracle;
WL-GLR \eqref{eq:glr}; the mixture procedure \eqref{eq:rule}; and the plug-in procedure \eqref{eq:WL-ACUSUM}. The observations are Gaussian with unit variance and an age-dependent mean: $X_n \sim \mathcal{N}(0,1)$ for $n < \nu$ and $X_n \sim \mathcal{N}(\mu_\theta(n-\nu+1), 1)$ for $n \ge \nu$. We consider four mean functions $\mu_\theta(j)$, $j \ge 1$.
\begin{itemize}
\item[(a)] \emph{Slope:} $\mu_\theta(j) = \theta j$, with $\theta \in \{0.005, 0.01, \dots, 0.25\}$; the true value is $0.02$.
\item[(b)] \emph{Spike:} $\mu_\theta(j) = A e^{-(j-1)/2} + c$, with $\theta = (A, c) \in \{0, 0.4, \dots, 4\} \times \{0, 0.06, \dots, 0.6\}$; the true value is $(2.4, 0.3)$.
\item[(c)] \emph{Kink:} $\mu_\theta(j) = 0.5 + 0.1\,(j-\theta)^+$, with $\theta \in \{0, 2, \dots, 300\}$; the true value is $300$.
\item[(d)] \emph{Onset:} $\mu_\theta(j) = 0.5 + (1 + e^{-(j-\theta)})^{-1}$, with the same parameter set and true value.
\end{itemize}
In (c) and (d) a constant shift of $0.5$ is followed by a second stage that begins at an unknown age. Under the true parameter it begins at age $300$, well beyond the delays reported below, so the observations before the alarm do not determine the parameter.

\begin{figure}[htbp]
\centering
\includegraphics[width=.6\linewidth]{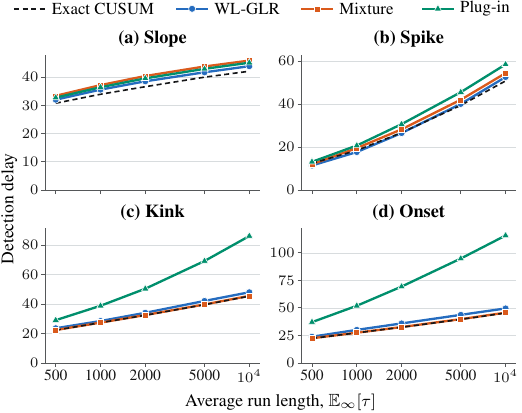}
\caption{Detection delay against the mean time to false alarm $\E{\infty}{\tau}$, for the four examples. The standard errors are at most $1$ sample.}
\label{fig:delay}

\end{figure}

In each example the parameter set is the grid given above: the supremum in \eqref{eq:glr} and the estimate \eqref{eq:plugin-est} are taken over the grid, and the prior $\Pi$ is uniform on it. The plug-in procedure uses $w = \infty$ and the centre of the grid as its initial value. The three window-limited procedures use the number of branches = 401 (or window size 400); the exact CUSUM keeps every branch. The threshold of each procedure is set so that $\E{\infty}{\tau} = 10^4$, that is, $\FAR{\tau} = 10^{-4}$, using $10^4$ sequences with no change (standard error $1\%$); Fig.~\ref{fig:delay} repeats this for values from $500$ to $10^4$. The delay is $\E{\nu,\theta}{\tau - \nu + 1 \,|\, \tau \ge \nu}$ at $\nu = 1000$, estimated from $10^4$ sequences.

\begin{table}[htbp]
\caption{Detection delay at $\E{\infty}{\tau} = 10^4$; in parentheses, its ratio to that of the exact CUSUM; standard errors of ratios $\leq 0.02$.
}
\label{tab:delay}
\centering
\begin{tabular}{@{}lcccc@{}}
\hline
 & Exact CUSUM & WL-GLR & Mixture & Plug-in \\
\hline
(a) Slope & 42.1 & 43.9 (1.04) & 45.9 (1.09) & 45.1 (1.07) \\
(b) Spike & 50.8 & 52.6 (1.04) & 54.4 (1.07) & 58.5 (1.15) \\
(c) Kink  & 45.4 & 48.0 (1.06) & 45.6 (1.01) & 86.2 (1.90) \\
(d) Onset & 45.4 & 49.5 (1.09) & 45.7 (1.01) & 115.8 (2.55) \\
\hline
\end{tabular}
\end{table}

Table~\ref{tab:delay} reports the delays. WL-GLR is within $4$--$9\%$ of the exact CUSUM in all four examples. The mixture procedure is within $1\%$ in (c) and (d), and $7\%$ and $9\%$ behind in (b) and (a). The plug-in procedure is $7\%$ behind in (a) and $15\%$ in (b), but takes $1.9$ and $2.6$ times as long as the exact CUSUM in (c) and (d). There, a parameter value that places the second stage at the current age fits the past observations as well as the true one, and it is selected whenever the latest observations happen to be large; the next observation is then scored against a mean well above $0.5$. The mixture averages over the parameter and does not incur this loss. With a second stage half as large (slope $0.05$ in (c), height $0.5$ in (d)), the plug-in's ratios are $1.36$ and $1.48$, and the mixture stays within $1\%$. Fig.~\ref{fig:delay} shows the same ordering at every false alarm level, with the plug-in's ratio in (c) and (d) growing with $\E{\infty}{\tau}$ (from $1.30$ and $1.66$ at $500$). In (b), WL-GLR is slightly faster than the exact CUSUM for $\E{\infty}{\tau} \le 1000$: the exact CUSUM is optimal only to first order.

The plug-in's initial value matters only in (b), where the first observation after the change carries much of the information: with the first grid point $(0,0)$ in place of the centre, its ratio there is $1.40$, and the other entries change by at most $0.05$. With window size $m = 200$, the delays are unchanged in (a), (c) and (d), and $1$--$5\%$ larger in (b). The thresholds found by simulation are $6.1$--$7.7$ for the mixture and $6.3$--$7.8$ for the plug-in, below the value $\log 10^4 \approx 9.2$ that suffices by Lemma~\ref{lem:fa}; those of WL-GLR are $7.4$--$9.2$.

On the two Gaussian examples of \cite{liang2023nonstationary}, with an exponentially growing and with a decaying mean, WL-GLR and the mixture are within $1.5\%$ of the exact CUSUM, and the plug-in within $0.2\%$ and $5\%$.

\section*{Acknowledgment}

This work is partially supported by NSF CMMI-2112533, ONR N000142412278, and the Coca-Cola Foundation. Part of the proofs are verified by GPT 6.3 Astra.

\appendix
\section{Proofs}

\begin{proof}[Proof of Lemma \ref{lem:fa}]
As in the proof of Lemma 2 of \cite{liang2023nonstationary}, define the statistic
\[
    R_n := \sum_{k=1}^{n} L_{n,k}, \quad R_0 := 0,
\]
and the corresponding stopping time $T_b := \inf\{n \ge 1 : R_n \ge e^b\}$. Each $L_{n,k}$ is nonnegative and ${\cal F}_n$-measurable, so $\tau_M(b)$ is a stopping time. Since $L_{n,k} \le R_n$ for $1 \le k \le n$, the statistic in \eqref{eq:rule} is at most $\log R_n$, and thus $\tau_M(b) \ge T_b$ for any choice of $m$. It therefore suffices to show that $\E{\infty}{T_b} \ge e^b$.

Under $\mathbb{P}_\infty$ the observation $X_n$ is independent of ${\cal F}_{n-1}$ and has density $p_0$. Hence, for every $\theta \in \Theta$ and $n \ge k$,
\[
    \E{\infty}{\frac{p_{1,n,k}^{\theta}(X_n)}{p_0(X_n)} \,\Big|\, {\cal F}_{n-1}} = \int_{\{p_0 > 0\}} p_{1,n,k}^{\theta} \, \D\mu \le 1,
\]
so that $\E{\infty}{\Lambda_{n,k}^{\theta} \,|\, {\cal F}_{n-1}} \le \Lambda_{n-1,k}^{\theta}$. Integrating with respect to $\Pi$ and using Tonelli's theorem,
\[
    \E{\infty}{L_{n,k} \,|\, {\cal F}_{n-1}} \le L_{n-1,k} \quad \text{for}~ n \ge k,
\]
i.e., $\{L_{n,k}\}_{n \ge k-1}$ is a nonnegative $(\mathbb{P}_\infty, {\cal F}_n)$-supermartingale with $L_{k-1,k} = 1$. Summing over $1 \le k \le n$, where the term $k = n$ contributes $L_{n-1,n} = 1$, we obtain
\begin{equation}
\label{eq:drift}
    \E{\infty}{R_n \,|\, {\cal F}_{n-1}} \le 1 + R_{n-1} \quad \text{for}~ n \ge 1.
\end{equation}
In particular $\E{\infty}{R_n} \le n$, and $\{R_n - n\}_{n \ge 0}$ is a $(\mathbb{P}_\infty, {\cal F}_n)$-supermartingale that starts at $R_0 - 0 = 0$.

For an integer $N \ge 0$, $T_b \wedge N := \min(T_b, N)$ is a bounded stopping time. Hence, by the optional sampling theorem for bounded stopping times, applied to the supermartingale $\{R_n - n\}_{n \ge 0}$,
\begin{equation}
\label{eq:stopped}
    \E{\infty}{R_{T_b \wedge N}} \le \E{\infty}{T_b \wedge N} .
\end{equation}

It suffices to assume that $\E{\infty}{T_b} < \infty$, since otherwise the statement is trivial. On the event $\{T_b \le N\}$ we have $R_{T_b \wedge N} = R_{T_b} \ge e^b$, and $R_{T_b \wedge N} \ge 0$ otherwise, so
\begin{align*}
    e^b \, \Prob{\infty}{T_b \le N} &\le \E{\infty}{R_{T_b \wedge N}} \\
    &\le \E{\infty}{T_b \wedge N} \le \E{\infty}{T_b} .
\end{align*}
Since $T_b < \infty$ almost surely, letting $N \to \infty$ gives $e^b \le \E{\infty}{T_b}$. Therefore $\E{\infty}{\tau_M(b)} \ge \E{\infty}{T_b} \ge e^b$.
Setting $b_\alpha = \abs{\log\alpha}$ gives $\E{\infty}{\tau_M(b_\alpha)} \ge 1/\alpha$, and \eqref{eq:fa} follows.
\end{proof}

\begin{proof}[Proof sketch of Lemma \ref{lem:regret}]
Fix $t, N$, write $\lambda^{\theta'} := \lambda^{\theta'}_{t+N-1,t}$, and let $\lambda^{\theta}$ be finite. For $\theta' = \theta + u$ with $\|u\| < r \le r_0$, Taylor's theorem gives
\[
\lambda^{\theta+u} \ge \lambda^{\theta} + \langle \nabla \lambda^{\theta}, u \rangle - \tfrac12 K_{t,N} \|u\|^2 .
\]
Since the ball is symmetric about $\theta$ and $\tfrac12 (e^{a} + e^{-a}) \ge 1$, the linear term can be dropped after integration, and by our assumption for the prior,
\begin{equation*}
\begin{split}
    L_{t+N-1,t} &\ge \pi_0 e^{\lambda^{\theta}} \int_{\|u\| < r} e^{-K_{t,N} \|u\|^2 / 2} \, \D u \\
    &\ge \pi_0 \, v_d \, r^d \, e^{\lambda^{\theta} - K_{t,N} r^2 / 2}.
\end{split}
\end{equation*}
If $K_{t,N} = \infty$, \eqref{eq:regret-bound} is trivial; otherwise, taking $r = \max\{ K_{t,N}, r_0^{-2} \}^{-1/2}$ gives $K_{t,N} r^2 \le 1$ and $r^{-2} = \max\{ K_{t,N}, r_0^{-2} \}$, which yields \eqref{eq:regret-bound}. For the last claim, fix $\delta \in (0,1)$: on the event $\{K_{t,N} < e^{(\delta/d) \gfun_{\nu,\theta}(N)}\}$, \eqref{eq:regret-bound} gives $D_{t,N}^{\theta} \le \frac{\delta}{2} \gfun_{\nu,\theta}(N) + C$ for a constant $C$, and $\gfun_{\nu,\theta}(N) \to \infty$ uniformly in $\nu$ because $\gfun_\theta^{-1}$ is finite, so \eqref{eq:H} gives \eqref{eq:R}.
\end{proof}

\begin{proof}[Proof of Theorem \ref{thm:delay}]
The first inequality in \eqref{eq:delay-delta} holds for every detection rule. For the second, we follow the proof of Theorem 2 of \cite{liang2023nonstationary}. Let $b$ be large enough that $N_{b,\delta} \le m_b$, and write $N = N_{b,\delta}$.

Since $N_{b,\delta} \ge \gfun_\theta^{-1}(b/(1-\delta)) \ge \gfun_{\nu,\theta}^{-1}(b/(1-\delta))$ for every $\nu \ge 1$, the definition \eqref{eq:inverse} of the inverse gives
\begin{equation}
\label{eq:block-growth}
    (1-\delta) \, \gfun_{\nu,\theta}(N_{b,\delta}) \ge b \quad \text{for all}~ \nu \ge 1 .
\end{equation}

\emph{One block.} Let $t \ge \nu \ge 1$ and consider the block of $N$ observations started at $t$. By the definition \eqref{eq:regret} of the regret, $\log L_{t+N-1,t} = \lambda_{t+N-1,t}^{\theta} - D_{t,N}^{\theta}$. If $\lambda_{t+N-1,t}^{\theta} > (1 - \frac{\delta}{2}) \gfun_{\nu,\theta}(N)$ and $D_{t,N}^{\theta} < \frac{\delta}{2} \gfun_{\nu,\theta}(N)$, then by \eqref{eq:block-growth}
\[
    \log L_{t+N-1,t} > (1-\delta) \, \gfun_{\nu,\theta}(N) \ge b .
\]
Therefore
\begin{align*}
    \left\{ \log L_{t+N-1,t} < b \right\}
    &\subseteq \left\{ \lambda_{t+N-1,t}^{\theta} \le \left( 1 - \tfrac{\delta}{2} \right) \gfun_{\nu,\theta}(N) \right\} \\
    &\quad \cup \left\{ D_{t,N}^{\theta} \ge \tfrac{\delta}{2} \, \gfun_{\nu,\theta}(N) \right\} ,
\end{align*}
and hence, for all $t \ge \nu \ge 1$,
\begin{equation}
\label{eq:block-failure}
    \Prob{\nu,\theta}{\log L_{t+N-1,t} < b} \le \eps_b ,
\end{equation}
where
\begin{align*}
    \eps_b &:= \sup_{t \ge \nu \ge 1} \Prob{\nu,\theta}{\lambda_{t+N-1,t}^{\theta} \le \left( 1 - \tfrac{\delta}{2} \right) \gfun_{\nu,\theta}(N)} \\
    &\quad + \sup_{t \ge \nu \ge 1} \Prob{\nu,\theta}{D_{t,N}^{\theta} \ge \tfrac{\delta}{2} \, \gfun_{\nu,\theta}(N)} .
\end{align*}
Since $N = N_{b,\delta} \to \infty$ as $b \to \infty$, conditions \eqref{eq:L} and \eqref{eq:R}, applied with $\delta/2$, give $\eps_b \to 0$.

\emph{Successive blocks.} Fix $\nu \ge 1$ and define $K_j := \nu + jN$ for $j \ge 0$, so that the $j$-th block consists of the observations $X_{K_j}, \dots, X_{K_{j+1}-1}$. At time $n = K_{j+1}-1$ we have $n - K_j + 1 = N \le m_b$, so the branch corresponding ot the hypothesized change-point $K_j$ is retained in \eqref{eq:rule}, and the statistic of $\tau_M(b)$ at this time is at least $\log L_{K_{j+1}-1, K_j}$. Hence, for every $\ell \ge 1$,
\[
    \left\{ \tau_M(b) - \nu + 1 > \ell N \right\} \subseteq \bigcap_{j=0}^{\ell-1} \left\{ \log L_{K_{j+1}-1, K_j} < b \right\} .
\]
The events on the right depend on disjoint blocks of observations, all after time $\nu - 1$. They are therefore independent of each other and of ${\cal F}_{\nu-1}$, and by \eqref{eq:block-failure} with $t = K_j \ge \nu$ each has $\mathbb{P}_{\nu,\theta}$-probability at most $\eps_b$. Thus
\[
    \Prob{\nu,\theta}{\tau_M(b) - \nu + 1 > \ell N \,|\, {\cal F}_{\nu-1}} \le \eps_b^{\ell} , \quad \ell \ge 0.
\]
As in (38) of \cite{liang2023nonstationary},
\begin{align*}
    &\E{\nu,\theta}{(\tau_M(b) - \nu + 1)^+ \,|\, {\cal F}_{\nu-1}} \\
    &\le N \sum_{\ell=0}^{\infty} \Prob{\nu,\theta}{\tau_M(b) - \nu + 1 > \ell N \,|\, {\cal F}_{\nu-1}} \\
    &\le N \sum_{\ell=0}^{\infty} \eps_b^{\ell} = \frac{N}{1 - \eps_b} ,
\end{align*}
for $b$ large enough that $\eps_b < 1$. Since the right-hand side does not depend on $\nu$,
\begin{equation}
\label{eq:wadd-bound}
    \WADDth{\tau_M(b)} \le \frac{N_{b,\delta}}{1 - \eps_b} \le \frac{\gfun_\theta^{-1}(b/(1-\delta)) + 1}{1 - \eps_b} .
\end{equation}

Since $\eps_b \to 0$ and $\gfun_\theta^{-1}(b/(1-\delta)) \ge \gfun_\theta^{-1}(b) \to \infty$ as $b \to \infty$, the right-hand side of \eqref{eq:wadd-bound} is $\gfun_\theta^{-1}(b/(1-\delta))(1+o(1))$. This is the second inequality in \eqref{eq:delay-delta}.
\end{proof}

\begin{proof}[Proof of Corollary \ref{cor:delay}]
The first inequality in \eqref{eq:delay} holds for every detection rule, and the second statement follows from the first and Lemma~\ref{lem:fa}. Thus it suffices to prove the second inequality in \eqref{eq:delay}.

\emph{The number of branches.} By \eqref{eq:W}, there is $c > 1$ such that $m_b \ge c \, \gfun_\theta^{-1}(b)$ for all sufficiently large $b$. By \eqref{eq:Gp}, there is $\delta_0 \in (0,1)$ such that $\gfun_\theta^{-1}(b/(1-\delta_0)) \le \frac{1+c}{2} \, \gfun_\theta^{-1}(b)$ for all sufficiently large $b$, and since $\gfun_\theta^{-1}$ is nondecreasing the same holds with any $\delta \in (0, \delta_0]$ in place of $\delta_0$. Hence, for $\delta \in (0, \delta_0]$ and all sufficiently large $b$,
\[
    \gfun_\theta^{-1}\left( \frac{b}{1-\delta} \right) < m_b , \quad \text{and thus} \quad N_{b,\delta} \le m_b .
\]
Since \eqref{eq:L} and \eqref{eq:R} hold at every level, Theorem~\ref{thm:delay} applies for every $\delta \in (0, \delta_0]$.

\emph{The limit.} Dividing \eqref{eq:delay-delta} by $\gfun_\theta^{-1}(b)$, we obtain for every $\delta \in (0, \delta_0]$
\begin{equation}
\label{eq:limsup}
    \limsup_{b \to \infty} \frac{\WADDth{\tau_M(b)}}{\gfun_\theta^{-1}(b)} \le \limsup_{b \to \infty} \frac{\gfun_\theta^{-1}(b/(1-\delta))}{\gfun_\theta^{-1}(b)} .
\end{equation}
The left-hand side does not depend on $\delta$. By \eqref{eq:Gp}, with $1 + u = 1/(1-\delta)$, the right-hand side tends to $1$ as $\delta \downarrow 0$. This yields the second inequality in \eqref{eq:delay}, and the proof is complete.
\end{proof}

\begin{proof}[Proof of Theorem~\ref{thm:lower}]
Write $b=|\log\alpha|$ and suppress $\theta$ in probabilities
and expectations. For fixed $\eps\in(0,1)$ set
\[
 N=\left\lfloor\inf_{\nu\ge1}
 g_{\nu,\theta}^{-1}((1-\eps)b)\right\rfloor .
\]
By \eqref{eq:U}, $N\sim g_\theta^{-1}((1-\eps)b)\to\infty$.
By \eqref{eq:Gp}, some $c>1$ satisfies
$g_\theta^{-1}(cx)\le 2g_\theta^{-1}(x)$ for all large $x$.
Iteration gives at most polynomial growth, so $\log N=o(b)$.

For each $\nu\ge1$, put $Y_\nu=\lambda^\theta_{\nu+N-1,\nu}$
and $G_\nu=g_{\nu,\theta}(N)=\mathbb E_\nu[Y_\nu]$.
The choice of $N$ and continuity give $G_\nu\le(1-\eps)b$ for every $\nu$, even if the infimum is not attained.
Finite KL divergence in \eqref{eq:growth} gives
$d\mathbb P_\nu/d\mathbb P_\infty=e^{Y_\nu}$ on
$\mathcal F_{\nu+N-1}$. Hence
$\mathbb E_\nu[Y_\nu^-]\le\mathbb E_\nu[e^{-Y_\nu}]\le1$,
where $y^-=\max\{-y,0\}$.
Let $B=(1-\eps/2)b$. Since $B-G_\nu\ge\eps b/2$, for any $\eta\in(0,1)$ we have
\begin{align*}
 \tfrac{\eps b}{2}\mathbb P_\nu(Y_\nu>B)
 &\le\mathbb E_\nu[(Y_\nu-G_\nu)^+]\\
 &=\mathbb E_\nu[(G_\nu-Y_\nu)^+]\\
 &\le\eta G_\nu+G_\nu\mathbb P_\nu\{Y_\nu\le(1-\eta)G_\nu\}+1.
\end{align*}
Divide by $b$ and take the supremum over $\nu$.
By \eqref{eq:L} at $t=\nu$, the resulting right-hand side has limit superior at most $\eta$ as $b\to\infty$. Letting $\eta\downarrow0$
gives $\sup_{\nu\ge1}\mathbb P_\nu(Y_\nu>B)=o(1)$.

Now fix $\tau\in\Ccal$. Since each finite alarm belongs to at most $N$ blocks of length $N$,
$\sum_{\nu\ge1}\mathbb P_\infty(\nu\le\tau<\nu+N)\le N$.
Since $\sum_{\nu\ge1}\mathbb P_\infty(\tau\ge\nu)
=\mathbb E_\infty[\tau]\ge e^b$, some deterministic $\nu$,
possibly depending on $\tau$, satisfies
$\mathbb P_\infty(\tau\ge\nu)>0$ and
\[
 \mathbb P_\infty(\tau<\nu+N\mid\tau\ge\nu)\le2Ne^{-b}.
\]
For this $\nu$, the two laws agree on $\mathcal F_{\nu-1}$ and hence on $\{\tau\ge\nu\}$. Also, $Y_\nu$ is independent of $\{\tau\ge\nu\}$ under
$\mathbb P_\nu$. Changing measure at $\nu+N-1$ on $\{Y_\nu\le B\}$ gives
\begin{align*}
 &\mathbb P_\nu(\tau<\nu+N\mid\tau\ge\nu)\\
 &\quad\le e^B\mathbb P_\infty(\tau<\nu+N\mid\tau\ge\nu)
       +\mathbb P_\nu(Y_\nu>B)\\
 &\quad\le 2Ne^{-\eps b/2}
       +\sup_{j\ge1}\mathbb P_j(Y_j>B)=o(1).
\end{align*}
The bound is uniform in $\tau$. On $\{\tau\ge\nu+N\}$ the
delay is at least $N$, so
$\inf_{\tau\in\Ccal}\SADDth{\tau}\ge N(1-o(1))$.

Taking reciprocals in \eqref{eq:Gp} with $x=(1-\eps)b$ and $u=\eps/(1-\eps)$ gives
\[
 \lim_{\eps\downarrow0}\liminf_{b\to\infty}
 \frac{g_\theta^{-1}((1-\eps)b)}{g_\theta^{-1}(b)}=1 .
\]
Together with $\WADDth{\tau}\ge\SADDth{\tau}$, this proves
\eqref{eq:lower}.
\end{proof}

\end{document}